\PassOptionsToPackage{table}{xcolor}
\documentclass[10pt,twocolumn,letterpaper]{article}

\usepackage[pagenumbers]{cvpr} %

\usepackage{url}
\usepackage{graphicx}
\usepackage{placeins}
\usepackage{pifont}
\usepackage{bm}
\usepackage{booktabs}
\usepackage{caption}
\usepackage{wrapfig}
\usepackage{capt-of}
\usepackage{tikz}
\usepackage{pgfplots}
\pgfplotsset{compat=1.18}
\usepackage{needspace}
\usepackage{float}
\usepackage{flafter}
\usepackage{balance}

\definecolor{piLight}{RGB}{205,205,205}
\definecolor{piDark}{RGB}{145,145,145}

\definecolor{hiwamLight}{RGB}{170,205,230}
\definecolor{hiwamDark}{RGB}{58,111,165}

\definecolor{hiwamblue}{RGB}{58, 111, 165}
\definecolor{baselinegray}{RGB}{170, 170, 170}

\definecolor{bestcolor}{RGB}{248, 210, 210}
\definecolor{secondcolor}{RGB}{250, 226, 188}
\definecolor{thirdcolor}{RGB}{249, 241, 190}

\newcommand{\best}[1]{\cellcolor{bestcolor}\textbf{#1}}
\newcommand{\second}[1]{\cellcolor{secondcolor}\textbf{#1}}
\newcommand{\third}[1]{\cellcolor{thirdcolor}#1}

\DeclareRobustCommand{\rankkey}[2]{{\setlength{\fboxsep}{1pt}\colorbox{#1}{\strut #2}}}

\definecolor{cvprblue}{rgb}{0.21,0.49,0.74}
\usepackage[pagebackref,breaklinks,colorlinks,allcolors=cvprblue]{hyperref}

\def\confName{CVPR}
\def\confYear{2027}

\title{Predicting Semantic Latents for Robust and Efficient World-Action Models}

\newcommand{\ours}{SLAP}

\author{
\textbf{Yiming Gong}$^{1}$ \quad
\textbf{Peter Schaldenbrand}$^{2}$ \quad
\textbf{Sandeep S. Zachariah}$^{1*}$ \quad \\
\textbf{Kaihua Chen}$^{3*}$ \quad
\textbf{Tarasha Khurana}$^{1*}$ \quad
\textbf{Deva Ramanan}$^{1}$\\[3pt]
$^{1}$Carnegie Mellon University \quad
$^{2}$Bosch \quad
$^{3}$Oxford University
}

\begin{document}

\makeatletter
\g@addto@macro\@maketitle{%
    \par
    \noindent
    \begin{minipage}{\textwidth}
        \centering
        \includegraphics[width=0.98\textwidth]
        {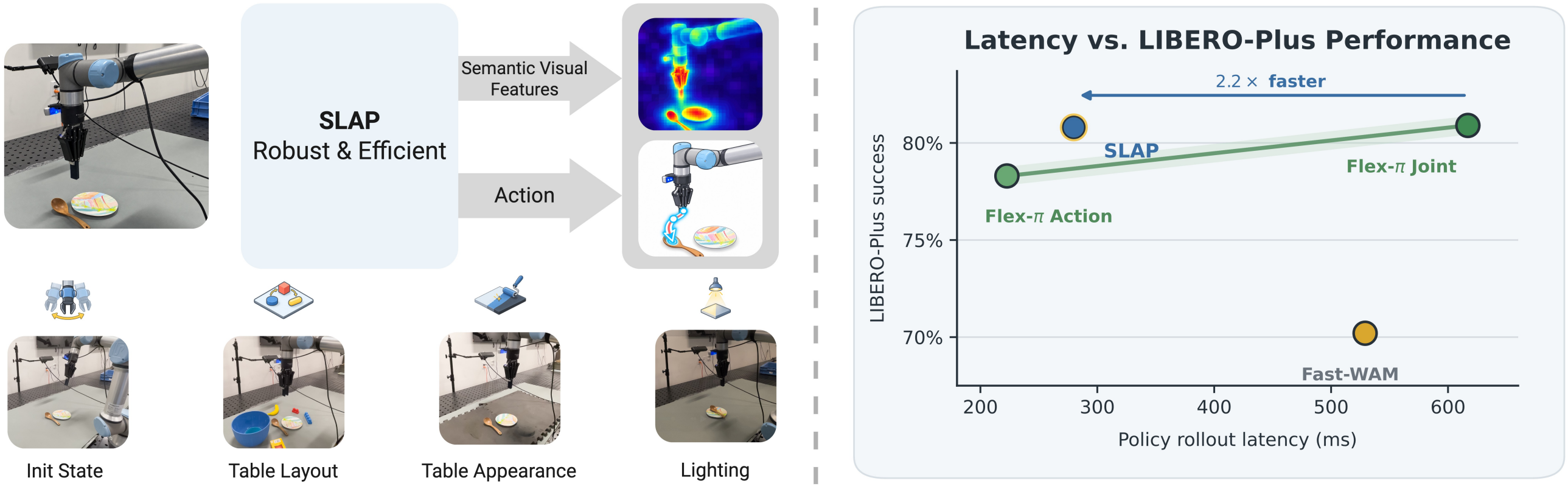}
        \captionof{figure}{
            \textbf{Overview of \ours{}.}
            (\textit{\textbf{left}}) SLAP is a WAM that repurposes a
            pretrained video model to predict future semantic visual
            representations (e.g., frozen DINO embeddings) rather than
            future pixels. This design enables real-world manipulation
            that is robust to variations in the robot's initial state,
            table layout, table appearance, and lighting.
            (\textit{\textbf{right}}) \ours{} achieves a favorable
            performance--efficiency trade-off on LIBERO-Plus, matching
            the success rate of Flex-$\pi$ (joint) while reducing
            latency by $2.2\times$.
        }
        \label{fig:teaser}
    \end{minipage}
    \par\vspace{10pt}
}
\makeatother

\maketitle

\begingroup
\renewcommand{\thefootnote}{\ensuremath{*}}
\footnotetext{Work done while at Carnegie Mellon University.}
\endgroup

\begin{abstract}
World-Action Models (WAMs) adapt pretrained video generative models for robot control by jointly predicting future pixels and actions. But pixel generation may be sensitive to nuisance factors like lighting and appearance, which are not relevant for robot control. We take the view that pixel generation is the right pre-training objective since it teaches general dynamic prior and is scalable, but the wrong post-training objective, since it makes model sensitive to nuisance factors, impacting the robustness of downstream robotic policy. We introduce \textbf{S}emantic \textbf{L}atent \textbf{A}ction \textbf{P}ost-Training ({\bf SLAP}), a pipeline for post-training video-generation models to predict semantic latents (e.g., frozen DINO encodings of future frames) and future actions. We further explore  design choices that enable post-training with limited robot data and enable real-time deployment on-robot. We design \ours{} as a Inverse Dynamics Model (IDM) which first regresses future semantic latents in a single forward pass, eliminating the need for expensive iterative video denoising during robot deployment. Then the intermediate keys and values cached in the model during visual latent prediction serve as conditions for action denoising. We further let \ours{} read out features from intermediate layers of the video transformer and drops the remaining parameters. We find that this improves the accuracy and efficiency of action generation for robot control. On real-world robot manipulation tasks with 30 demonstrations, \ours{} outperforms the strong VLA, $\pi_{0.5}$, particularly for out-of-distribution deployment conditions with perturbations. On challenging out-of-distribution simulation benchmarks such as LIBERO-Plus, \ours{} produces close to state-of-the-art results, matching the performance of concurrent work such as Flex-$\pi$(joint) while being over 2X faster while trained with 50X less robot data. Project website: \href{https://nickgong1.github.io/slap-project/}
{\texttt{https://nickgong1.github.io/slap-project/}}
\end{abstract}

\section{Introduction}
\label{sec:intro}

Pretrained video diffusion models~\cite{wan,svd,cogvideox} have recently emerged as a compelling foundation for robot learning, as large-scale video pretraining captures rich priors over temporal dynamics, object interactions, and scene geometry. Building on these priors, a growing body of work repurposes video and image generative models for control, either by extracting predictive visual representations for downstream policies~\cite{vpp,mimic-video,unipi,susie}, or by jointly modeling future observations and robot actions within World-Action Models (WAMs)~\cite{lingbot-va,dreamzero,fastwam,motus,gr2}. Together, these approaches suggest that generative visual pretraining provides a promising foundation for embodied control, complementary to conventional Vision-Language-Action (VLA) models~\cite{pi0,pi0.5,openvla,openvla-oft,rt1,rt2,roboflamingo}.

Despite their strong empirical performance, most existing WAMs retain the pixel-level video-generation objective of their pretrained backbone. In this formulation, future visual observations are modeled through diffusion or flow matching in pixel or VAE latent space, implicitly assuming that accurate visual reconstruction provides a useful learning signal for downstream action generation. We identify two limitations to this design. First, pixel-accurate future prediction may be unnecessarily detailed for control. Manipulation depends primarily on properties such as object identity, scene geometry, object configuration, and interaction dynamics, while low-level appearance details such as texture, lighting, and sensor characteristics are often irrelevant to the desired action and can vary substantially across environments. Optimizing for these may therefore encourage representations that fit the training distribution without generalizing. %
Second, pixel-level prediction is expensive: diffusion-based WAMs typically require multiple evaluations of a large video backbone to iteratively denoise the visual future, introducing substantial inference latency for closed-loop control.

While we take the perspective that pixel generation is the right pretraining objective (since it teaches general dynamic prior and is scalable), we believe that the more compact semantic latent is better post-training objective that helps model anchor to more action relevant information. Semantic features are less sensitive to environmental nuisance factors, such as lighting or background clutter, and do not distract the model with too much action-irrelevant training signal. We introduce \ours{}, which replaces future prediction of pixels with future prediction of semantic latents. We further make thoughtful engineering designs so that \ours{} can benefit from limited robot data post-training and enables real-time deployment on-robot. Specifically, we post-train the video generation backbone to directly \textit{regress} future features produced by frozen visual encoders such as DINO, SigLIP, and V-JEPA~\cite{dinov3,siglip,vjepa}, which eliminates the need for iterative video denoising. During policy inference, \ours{} behaves as an IDM, which first predicts the future semantic latents in a single forward pass. \ours{} caches the keys and values in the visual branch attention and uses them as conditions for action denoising. This design helps us achieve good policy performance with low inference latency, and we mark this as one of our key design differences from some of our concurrent works. We show a detailed comparison with them in Appendix Sec.~\ref{sec:supp_model_arch_design}.
We further find that not all layers of the pretrained video transformer are necessary for effective control. The early half layers provide stronger action-relevant features than the generation-specialized final layers, motivating an intermediate-readout design that both improves policy performance and further reduces inference cost. All together, these design choices enable post-training with limited robot data (as few as 30 demonstrations per real robot task) and enable real-time deployment (3.5 Hz) on-robot.

Empirically, \ours{} remains competitive with strong VLA and WAM baselines on simulation benchmarks like LIBERO and RoboTwin~\cite{libero,robotwin}. On the more challenging, perturbation-heavy LIBERO-Plus benchmark~\cite{libero-plus}, \ours{} further achieves substantially stronger robustness under environmental distribution shifts. Finally, we show that this strong performance and robustness transfer to real world robot manipulations. We conduct a series of real world environmental perturbations (gripper initial position, table layout, table appearance, lighting), and \ours{} demonstrates better performance comparing to the strong VLA baseline $\pi_{0.5}$. Notably, \ours{} achieves these results using no large-scale robot-data pretraining. This is particularly important compared with representative VLA and WAM models such as Flex-$\pi$~\cite{flexpi} and $\pi_{0}$~\cite{pi0}, which rely on substantial robot-data pretraining, using approximately 500 and 10k hours of robot data, respectively.

\section{Related Work}

\noindent\textbf{Vision-Language-Action Models.}
Vision-Language-Action (VLA) models learn robot policies by mapping visual observations and language directly to actions, typically without explicitly modeling future scene evolution.
Representative approaches include
OpenVLA~\mbox{\cite{openvla}},
OpenVLA-OFT~\mbox{\cite{openvla-oft}},
$\pi_0$~\mbox{\cite{pi0}},
$\pi_{0.5}$~\mbox{\cite{pi0.5}},
RT-1~\mbox{\cite{rt1}},
RT-2~\mbox{\cite{rt2}}, and
RoboFlamingo~\mbox{\cite{roboflamingo}}.
This paradigm has enabled strong generalization through large-scale multimodal pretraining, but it often relies on backbones pretrained on static image-text data and therefore does not directly exploit predictive structure over future world dynamics.

\noindent\textbf{World-Action Models and video-based policy learning.}
A parallel line of research explores how pretrained video generative models can serve as foundations for robot control by exploiting their learned representations of dynamics, interactions, and scene structure over time. One group of methods uses generated visual futures as an explicit intermediate for control. SuSIE \cite{susie} generates intermediate visual subgoals with an image-editing diffusion model and executes them with a separate low-level goal-conditioned policy, while UniPi and NovaFlow \cite{unipi, novaflow} formulate policy learning as text-guided video generation and then derive actions with learned or heuristic inverse dynamics modeling. A second group uses video models primarily as predictive backbones for action learning. VPP and Mimic-Video \cite{vpp,mimic-video} condition policy learning on predictive visual representations extracted from a video diffusion model rather than acting directly from generated pixels. More recent world-action models couple future world modeling and action generation more tightly within a shared architecture: LingBot-VA \cite{lingbot-va} learns frame prediction and policy execution simultaneously in an autoregressive diffusion framework; DreamZero \cite{dreamzero} jointly models future world states and actions with a pretrained video diffusion backbone; Fast-WAM \cite{fastwam} studies whether the benefits of WAMs come from joint video-action training or explicit future imagination at test time; and Motus \cite{motus} unifies video generation, action modeling, and related embodied capabilities within a latent action world model. Our work is most closely related to this latter line. However, unlike prior methods that retain a pixel-level generation objective during training, we directly train the video backbone to regress action-relevant visual semantic latents without iterative denoising at inference time.

\section{Method}

\begin{figure*}[t]
    \centering
    \includegraphics[width=0.7\textwidth]{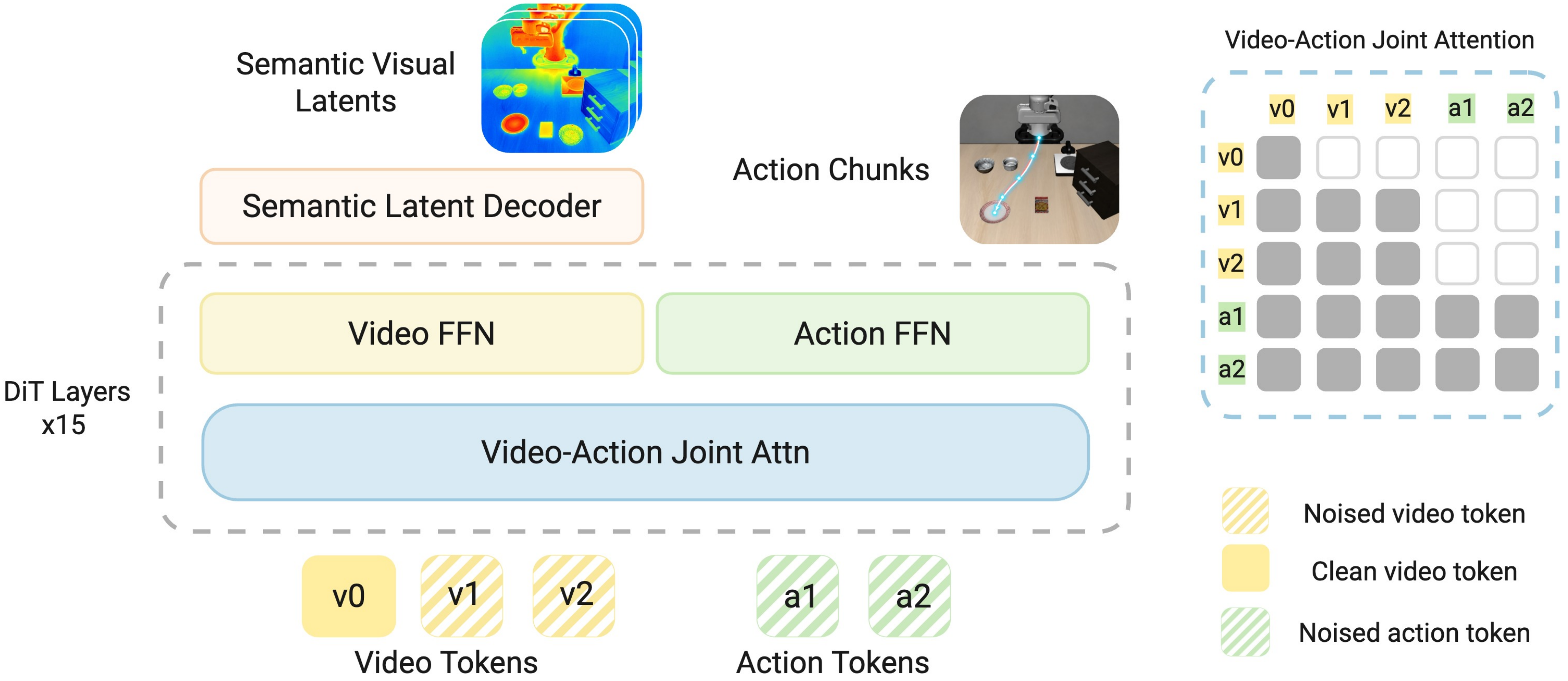}
    \caption{
    \ours{} consists of a mixture of transformers (\textit{\textbf{left}}) that conditions on the current visual frame token (v0) and denoises future video tokens (v1,v2) and future action tokens (a1,a2). Each transformer block is composed of joint attention (blue) followed by modality-specific attention and FFN layers for video (yellow) and action (green). Video tokens are supervised to predict semantic latents (e.g., frozen DINO) using a from-scratch trained decoder. %
    Action tokens are trained with the standard flow-matching objective. Both predictions are read out from an intermediate DiT layer (layer 15).
    (\textit{\textbf{right}}) To enable efficient inference, we make use of a sparse attention mask where visual tokens do not attend to actions tokens, but action tokens attend to both action and visual tokens. By training with full noise ($t=1$) on video tokens but standard noise on action tokens $t \sim \mathcal{U}(0,1)$, inference can be made efficient, requiring only a single forward pass of video branch (Fig.~\ref{fig:arxiv_inference_overview}).
    }
    \label{fig:method_overview}
\end{figure*}

\subsection{Model Design}

\noindent\textbf{Architecture.}
We build upon WAN2.2 TI2V 5B~\cite{wan}, a video diffusion transformer pretrained on web-scale video data. We adopt a similar architecture design as Fast-WAM and LingBot-VA~\cite{lingbot-va,fastwam} that augments the backbone with action tokens. As shown in Fig.~\ref{fig:method_overview}, we modify the original self-attention layer of WAN to create Vision-Action Joint Attention: under this structured attention mask, video tokens attend only to video tokens, while action tokens attend to both video and action tokens. The video stream therefore provides the visual context for action generation without receiving information from the action stream.

After video-conditioned attention, separate cross-attention and FFN layers are used for the two branches. The video branch is conditioned on T5 instruction embeddings~\cite{t5}, while the action branch is conditioned on the same instruction embeddings together with encoded current robot proprioceptive states.

\noindent\textbf{Training Design.}
We start from the standard World-Action Model (WAM) formulation, in which a video backbone models future visual observations while an action branch predicts future action chunks. Prior WAMs typically train both branches with diffusion or flow-matching objectives, jointly denoising future video pixels and actions. We retain the standard flow-matching objective for action prediction, but replace the video-generation objective with direct regression of semantic latents.

Let $\bm{v}$ denote the target future video latents. A standard video diffusion formulation constructs a noisy input by sampling Gaussian noise $\bm{\epsilon} \sim \mathcal{N}(0,I)$ and a timestep $t \sim \mathcal{U}(0,1)$:
\begin{equation}
\label{eq:video_flow_matching}
\bm{v}^{t}
=
(1-t)\bm{v}
+
t\bm{\epsilon}.
\end{equation}
Standard WAMs then train the video branch to predict a flow matching target taking $\bm{v}^{t}$ as input.

In \ours{}, we always set $t=1$ for the video branch, such that the future video input is pure Gaussian noise, i.e.,
\begin{equation}
\bm{v}^{t}=\bm{\epsilon}.
\end{equation}
Instead of reconstructing the target future video, the model predicts future visual semantic latents.

Let $\bm{d}$ denote the target latents extracted from the future frames using a frozen vision encoder. We use DINOv3~\cite{dinov3} as our default representation target and additionally study SigLIP~\cite{siglip} and V-JEPA~\cite{vjepa}. Given the initial observation $o$ and language instruction $l$, we optimize the video branch with
\begin{equation}
\label{eq:representation_loss}
\mathcal{L}_{\mathrm{REP}}
=
1-\mathrm{Avg}\!\left(
\mathrm{sim}\!\left(
f_{\theta}(o,\bm{v}^{t},t,l),
\bm{d}
\right)
\right),
\end{equation}
where $f_{\theta}$ denotes the video branch and $\mathrm{sim}(\cdot,\cdot)$ denotes cosine similarity. We compute the similarity at each spatiotemporal token and average across all frames and tokens. One benefit of our post-training pipeline is that we need not align semantic outputs to the pre-trained video VAE space, which can often be difficult~\cite{vpp}.

For the action branch, we retain the standard flow-matching formulation. Let $\bm{a}$ denote a target action chunk. We construct the noisy action input as
\begin{equation}
\label{eq:action_input}
\bm{a}^{t}
=
(1-t)\bm{a}
+
t\bm{\epsilon},
\end{equation}
where $t\sim\mathcal{U}(0,1)$ and $\bm{\epsilon} \sim\mathcal{N}(0,I)$. The action branch is optimized with
\begin{equation}
\label{eq:action_flow_matching_loss}
\mathcal{L}_{\mathrm{Action}}
=
\mathbb{E}_{\bm{a},\bm{\epsilon},t}
\left[
\left\|
g_{\phi}(\bm{a}^{t},t,l,p)
-
(\bm{\epsilon}-\bm{a})
\right\|_2^2
\right],
\end{equation}
where $g_{\phi}$ denotes the action branch and $p$ denotes the robot proprioceptive state.

The final training objective is
\begin{equation}
\label{eq:final_loss}
\mathcal{L}
=
\mathcal{L}_{\mathrm{REP}}
+
\mathcal{L}_{\mathrm{Action}}.
\end{equation}

\begin{figure*}[t]
    \centering
    \includegraphics[width=0.9\textwidth]{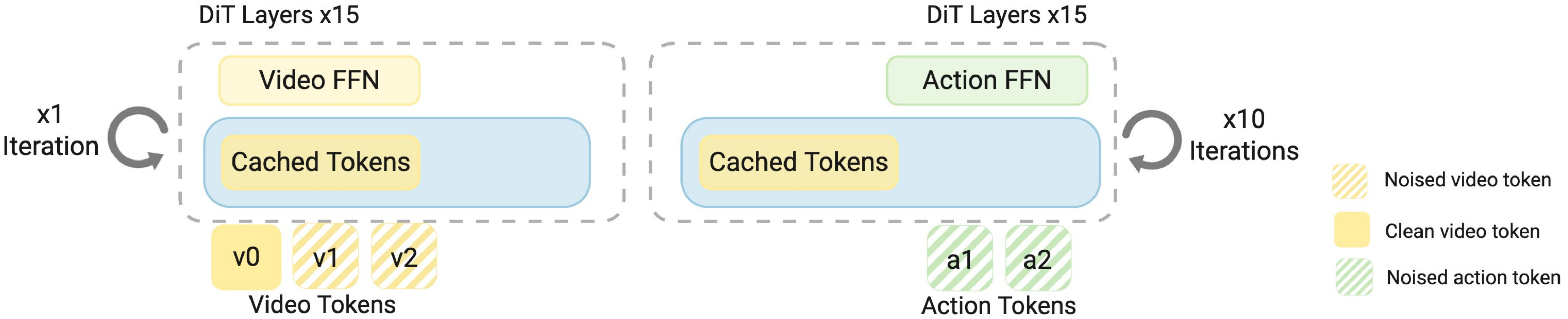}
    \caption{
    {\bf \ours{} is efficient for inference} because video tokens serve as a cacheable context for action prediction. Inference begins with a {\em single} (1x) forward pass of the video branch ({\bf \textit{left}}). We need not run the semantic latent decoder since it is not needed to predict actions. Rather, we KV-cache the 15 layers of transformed video tokens. These tokens serve as a conditioning context for an action diffusion policy
    ({\bf \textit{right}}), which makes use of many (10x) denoising iterations. Importantly, given $V$ video tokens and $A$ action tokens, joint attention becomes $O(A^2+AV)$ instead of $O((A+V)^2)$ because one does not need to transform video tokens. This means that inference is effectively the same cost as self-attention within action tokens and cross-attention to video tokens.
    }

    \label{fig:arxiv_inference_overview}
\end{figure*}

\noindent\textbf{Inference Design.}
\ours{} is an Inverse Dynamics Model which first predicts the future visual semantic latents, then denoises actions conditioned on the cached keys and values in the visual branch attention. The video branch of \ours{} is trained to predict the target representation directly from $t=1$, so the visual future can instead be obtained in a single forward pass. As illustrated in Fig.~\ref{fig:arxiv_inference_overview} left hand side, we first run the video branch once. Since video tokens do not attend to action tokens, their key-value states remain fixed throughout subsequent action generation and can therefore be cached. We then perform iterative denoising only in the action branch, reusing the cached visual states at every denoising step. This avoids repeatedly evaluating the substantially larger video backbone while retaining flow matching for action generation.

\subsection{Intermediate Read-out Layer Design}
\label{sec:readout_layer}

Another important design choice in \ours{} is the layer from which the video and action predictions are read out. Rather than using the final layer of the video diffusion transformer, we read out both branches from an intermediate layer $K$, as illustrated in Fig.~\ref{fig:method_overview}. Layers after $K$ are discarded during both training and inference, and both the visual representation prediction and action prediction are computed directly from the features at layer $K$.

This design is motivated by the observation from ~\cite{video_model_3d} that the deepest layers of video diffusion transformers become increasingly specialized toward the native video-generation objective. The later layers may therefore emphasize fine-grained reconstruction details that are useful for pixel generation but less relevant for control. Intermediate layers, in contrast, can retain high-level scene structure and dynamics without fully specializing toward the final reconstruction objective.

The intermediate read-out also directly reduces computation by shortening the backbone used during both visual prediction and action generation. We study the effect of $K$ in Sec.~\ref{sec:ablations} and find that a middle-layer read-out achieves the best performance while further reducing inference cost.

\section{Experiments}
\label{sec:experiments}

\subsection{Implementation Details}
\label{sec:implementation_details}

We use the pretrained WAN2.2 TI2V 5B~\cite{wan} as the video backbone. The action expert backbone is warm-started from the pretrained video DiT via variance-preserving linear interpolation of its weights to the target hidden dimension ($3072 \rightarrow 1024$), while task-specific input and output projections are randomly initialized. We use read-out layer $K=15$ unless otherwise specified.

For data processing, we follow the Fast-WAM convention~\cite{fastwam} and temporally downsample input videos by a factor of 4, resulting in 9 frames per chunk. The action horizon is 32. During training, we predict the full 32-step action chunk, and at inference time execute the predicted actions over the entire horizon.

We use all camera views provided by each dataset. In LIBERO and LIBERO-Plus, the observation consists of a third-person agent view and a gripper-mounted view. RoboTwin additionally provides two gripper-mounted cameras, one for each robot hand, together with the agent view. Our real-world setup follows the LIBERO configuration, using a third-person agent view and a single gripper-mounted view. For all settings, the available views are concatenated into a single frame before being processed by the visual backbone.

All experiments are conducted using either 8$\times$ NVIDIA H100 GPUs or 8$\times$ NVIDIA A6000 GPUs. We train all models using AdamW with a learning rate of $1\times10^{-4}$, weight decay of $0.01$, and a cosine annealing learning-rate scheduler.

\subsection{Experimental Setup}
\label{sec:experimental_setup}

\noindent\textbf{LIBERO and LIBERO-Plus.}
We evaluate on LIBERO~\cite{libero}, a standard benchmark for language-conditioned robot manipulation, and LIBERO-Plus~\cite{libero-plus}, which evaluates robustness under controlled environmental perturbations. LIBERO contains four task suites---Spatial, Object, Goal, and Long---covering different forms of manipulation and compositional difficulty. For LIBERO, we evaluate 50 rollouts per task, resulting in 2,000 rollouts across the four suites, and report task success rate.

LIBERO-Plus perturbs the original LIBERO environments along seven dimensions: camera viewpoint, robot appearance, language, lighting, background, sensor noise, and object layout. We follow the official LIBERO-Plus evaluation protocol and report success rate over approximately 10K perturbed rollouts. Importantly, the same policy trained on LIBERO is evaluated directly on LIBERO-Plus without further adaptation, making the benchmark a direct measure of robustness to environmental distribution shift.

\noindent\textbf{RoboTwin.}
We additionally evaluate on RoboTwin 2.0~\cite{robotwin}, a large-scale benchmark for bimanual manipulation with strong domain randomization. We follow the multi-task training and evaluation setup of Fast-WAM~\cite{fastwam}. Specifically, we train on a mixture of 2,500 demonstrations collected in clean scenes and 25,000 demonstrations collected under heavy scene randomization, spanning more than 50 bimanual manipulation tasks. For evaluation, we report the average success rate over 100 rollouts per task under both the \textit{Clean} and \textit{Randomized} settings. We put the RoboTwin evaluation results in supplementary material.

\noindent\textbf{Real-Robot Setup.}
We further evaluate \ours{} on a real-world manipulation platform consisting of a Universal Robots UR5e arm equipped with a Robotiq 2F-140 parallel gripper. Visual observations are provided by two cameras: an Intel RealSense camera mounted on the robot wrist and an external ZED camera providing a third-person view of the full tabletop workspace.

\begin{figure*}[t]
    \centering
    \includegraphics[width=\textwidth]{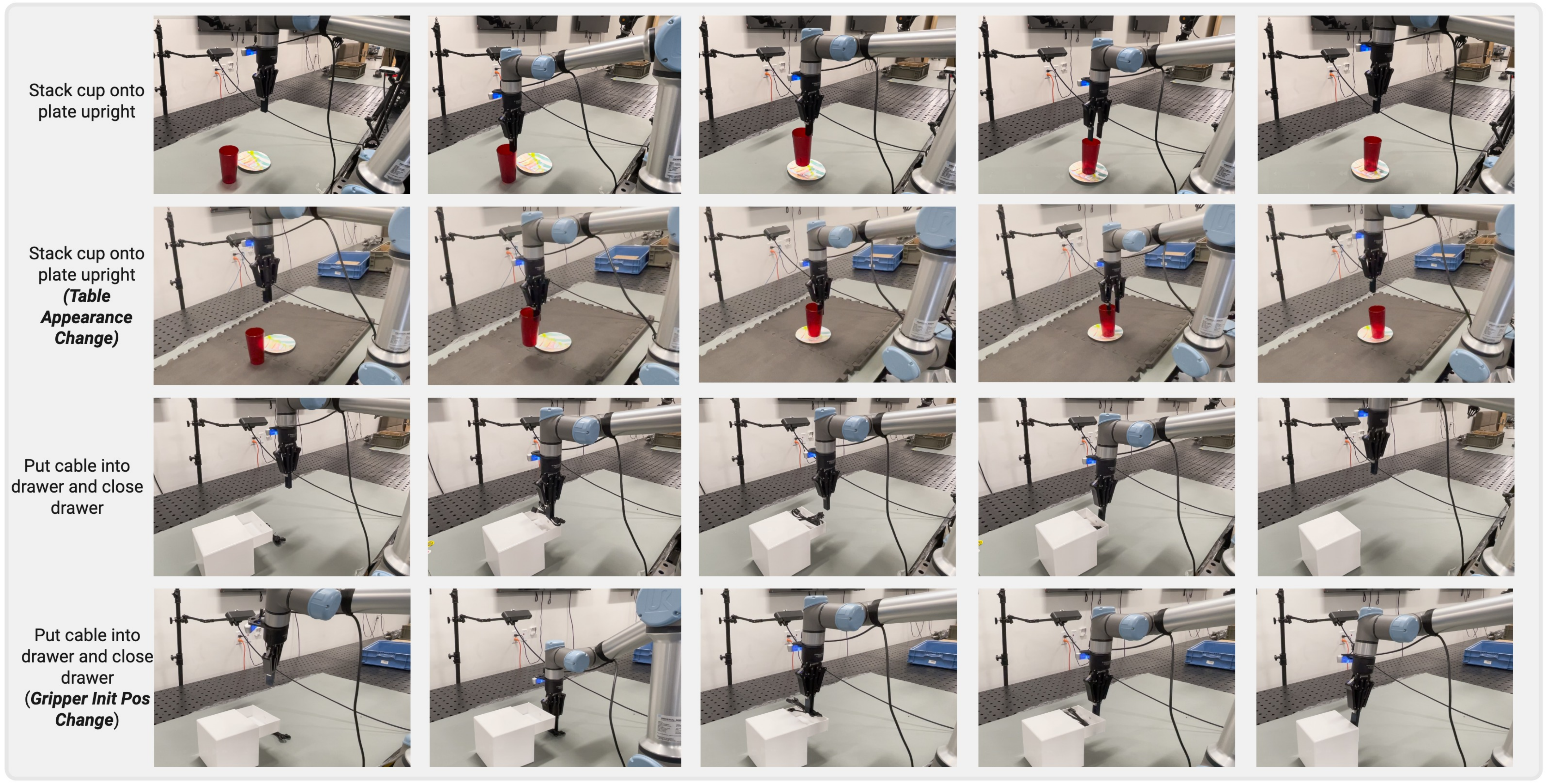}
    \caption{
        Illustrations of real-robot tasks.
        Cup placement requires the robot to precisely grasp the
        rim of the cup and place it upright on a smooth plate.
        Cable organization is a long-horizon task that requires
        the robot to pick up deformable cables, place them in
        the drawer, and properly close the drawer. We also show two environmental perturbations we designed and applied on the two tasks respectively (table appearance change \& gripper initial position change).
    }
    \label{fig:real_robot_exp}
\end{figure*}

We construct four manipulation tasks spanning different levels of control difficulty. For rigid-object pick-and-place, the robot is instructed to pick up either a fork or a spoon and place it onto a plate, resulting in two separate tasks. To evaluate more precise manipulation, we include a cup-placement task in which the robot must grasp a cup near its rim and place it upright on a smooth plate surface without tipping over. Finally, we consider a longer-horizon deformable-object task in which the robot must pick up a cable, place it inside an open drawer, and subsequently close the drawer. Some task demonstrations and perturbation examples are shown in Fig.~\ref{fig:real_robot_exp}

For each task, we collect 30 demonstrations for training. At evaluation time, we test the learned policy under both the original training configuration (\textbf{ID}) and four out-of-distribution perturbations (\textbf{OOD}) designed to probe robustness of the model. Specifically, we consider: (1) a large shift in the initial robot gripper position, (2) reduced ambient lighting, (3) modified tabletop layout with previously unseen distractor objects, and (4) a substantial change in tabletop appearance by placing a black mat over the workspace and positioning all task objects on top of it. For each task and each evaluation condition, we perform 5 independent rollouts and report task success rate.

\noindent\textbf{Baselines.}
We compare \ours{} against representative VLA and WAM approaches. For VLA baselines, we include strong pretrained policies such as OpenVLA-OFT ~\mbox{\cite{openvla-oft}}, $\pi_{0.5}$~\mbox{\cite{pi0.5}}, and VLA-JEPA~\cite{vlajepa}. For WAM baselines, we primarily compare against recent models, including Fast-WAM~\cite{fastwam}, LingBot-VA~\cite{lingbot-va}, and Flex-$\pi$ \cite{flexpi}. Additional results from prior methods are included in the corresponding benchmark tables for completeness. we also indicate whether each method uses large-scale robot-data pretraining before downstream adaptation.

\begin{table*}[t]
\centering
\small
\setlength{\tabcolsep}{4.0pt}
\renewcommand{\arraystretch}{1.08}
\resizebox{0.8\textwidth}{!}{%
\begin{tabular}{l c|cc|ccccccc}
\toprule
\textbf{Method}
& \textbf{Robot PT}
& \textbf{Orig.}
& \textbf{Plus}
& \textbf{Cam.}
& \textbf{Robot}
& \textbf{Lang.}
& \textbf{Light}
& \textbf{BG}
& \textbf{Noise}
& \textbf{Layout} \\
\midrule

\multicolumn{11}{c}{\textit{VLAs}} \\
\midrule

OpenVLA~\cite{openvla}
& Yes
& 76.5
& 15.6{\scriptsize($\downarrow$60.9)}
& 0.8 & 3.5 & 23.0 & 8.1 & 34.8 & 15.2 & 28.5 \\

OpenVLA-OFT~\cite{openvla-oft}
& Yes
& 97.1
& 69.6{\scriptsize($\downarrow$27.5)}
& 56.4 & 31.9 & 79.5 & 88.7 & 93.3 & 75.8 & 74.2 \\

NORA~\cite{nora}
& Yes
& 87.9
& 39.0{\scriptsize($\downarrow$48.9)}
& 2.2 & 37.0 & 65.1 & 45.7 & 58.6 & 12.8 & 62.1 \\

UniVLA~\cite{univla}
& Yes
& 95.2
& 42.9{\scriptsize($\downarrow$52.3)}
& 1.8 & 46.2 & 69.6 & 69.0 & 81.0 & 21.2 & 31.9 \\

$\pi_{0}$~\cite{pi0}
& Yes
& 94.1
& 53.6{\scriptsize($\downarrow$40.5)}
& 13.8 & 6.0 & 58.8 & 85.0 & 81.4 & 79.0 & 68.9 \\

$\pi_{0}$-Fast~\cite{pi0_fast}
& Yes
& 85.5
& 61.6{\scriptsize($\downarrow$23.9)}
& 65.1 & 21.6 & 61.0 & 73.2 & 73.2 & 74.4 & 68.8 \\

RIPT-VLA~\cite{riptvla}
& Yes
& 97.5
& 68.4{\scriptsize($\downarrow$29.1)}
& 55.2 & 31.2 & 77.6 & 88.4 & 91.6 & 73.5 & 74.2 \\

VLA-JEPA~\cite{vlajepa}
& Yes
& 97.2
& 79.5{\scriptsize($\downarrow$17.7)}
& 63.3
& 67.1
& \second{85.4}
& 95.6
& \third{93.6}
& 66.3
& \second{85.1} \\

$\pi_{0.5}$~\cite{pi0.5}
& Yes
& 96.9
& \best{84.7}{\scriptsize($\downarrow$12.2)}
& \third{72.2}
& \second{76.8}
& \third{85.1}
& \third{96.2}
& \best{95.5}
& 87.0
& \best{86.9} \\

ELAN4D~\cite{elan4d}
& Yes
& 97.0
& 78.2{\scriptsize($\downarrow$18.8)}
& 63.7
& 70.7
& 77.8
& 89.8
& 91.4
& 79.9
& 81.4 \\

\midrule
\multicolumn{11}{c}{\textit{WAMs}} \\
\midrule

WorldVLA~\cite{worldvla}
& No
& 79.1
& 25.0{\scriptsize($\downarrow$54.1)}
& 0.1 & 27.9 & 41.6 & 43.7 & 17.1 & 10.9 & 38.0 \\

LingBot-VA~\cite{lingbot-va}
& Yes
& \best{98.5}
& 69.5{\scriptsize($\downarrow$29.0)}
& 40.9
& \best{83.0}
& \best{86.4}
& 82.3
& 53.1
& 64.4
& 76.2 \\

Fast-WAM~\cite{fastwam}
& No
& \third{97.6}
& 70.2{\scriptsize($\downarrow$27.4)}
& 48.1
& \third{72.5}
& 70.0
& \second{96.7}
& 66.0
& 69.7
& 78.1 \\

Flex-$\pi$(full joint)~\cite{flexpi}
& Yes
& \best{98.5}
& \second{80.9}{\scriptsize($\downarrow$17.6)}
& \second{73.7}
& 53.1
& 84.3
& 91.9
& \second{93.8}
& \second{93.4}
& \third{82.9} \\

Flex-$\pi$(action-only)~\cite{flexpi}
& Yes
& \second{98.4}
& 78.3{\scriptsize($\downarrow$20.1)}
& 71.9
& 50.7
& 83.3
& 91.9
& 91.9
& \third{91.5}
& 80.4 \\

\midrule

\textbf{\ours(WAN2.2)}
& No
& 97.3
& \third{80.8}{\scriptsize($\downarrow$16.5)}
& \best{90.2}
& 55.5
& 81.2
& \best{97.1}
& 65.4
& \best{95.3}
& 78.4 \\

\bottomrule
\end{tabular}%
}
\caption{
\textbf{Success rates on LIBERO (Orig) and LIBERO-Plus,}
with the performance drop shown in parentheses and per-category breakdown for LIBERO-Plus with \rankkey{bestcolor}{first}, \rankkey{secondcolor}{second}, and \rankkey{thirdcolor}{third} place denoted. \textbf{Robot PT} indicates whether the method uses large-scale robot-data pretraining
prior to LIBERO fine-tuning. %
As LIBERO results are quite saturated, we focus on the more challenging LIBERO-Plus: \ours{} matches prior art (Flex-$\pi$) while being trained on $50 \times$ less robot data and being $2.2 \times$ faster.}
\label{tab:libero_combined}
\end{table*}

\subsection{Main Results}
\label{sec:main_results}

\noindent\textbf{LIBERO.}
As shown in Tab.~\ref{tab:libero_combined}, \ours{} achieves competitive performance on LIBERO despite using no robot data pretraining. Whereas OpenVLA and $\pi_0$ are pretrained on approximately 970K robot demonstrations and over 10K hours of robot data, respectively~\cite{open_x-embodiment,openvla,pi0}, \ours{} is trained directly on LIBERO for 20K iterations. This result demonstrates that large-scale video pretraining provides strong transferable priors for downstream manipulation.

\noindent\textbf{LIBERO-Plus.}
On LIBERO-Plus, \ours{} achieves 80.8\% overall success, outperforming Fast-WAM by 10.6 percent and achieving comparable performance with Flex-$\pi$(Joint) despite using the same family of video-pretrained backbone without large scale robot pretraining. It performs best under Camera (90.2), Light (97.1), and Noise (95.3) perturbations while remaining competitive across the other categories. These results support our hypothesis that semantic future representation prediction produces policies that are less sensitive to environmental variation than pixel-level prediction.

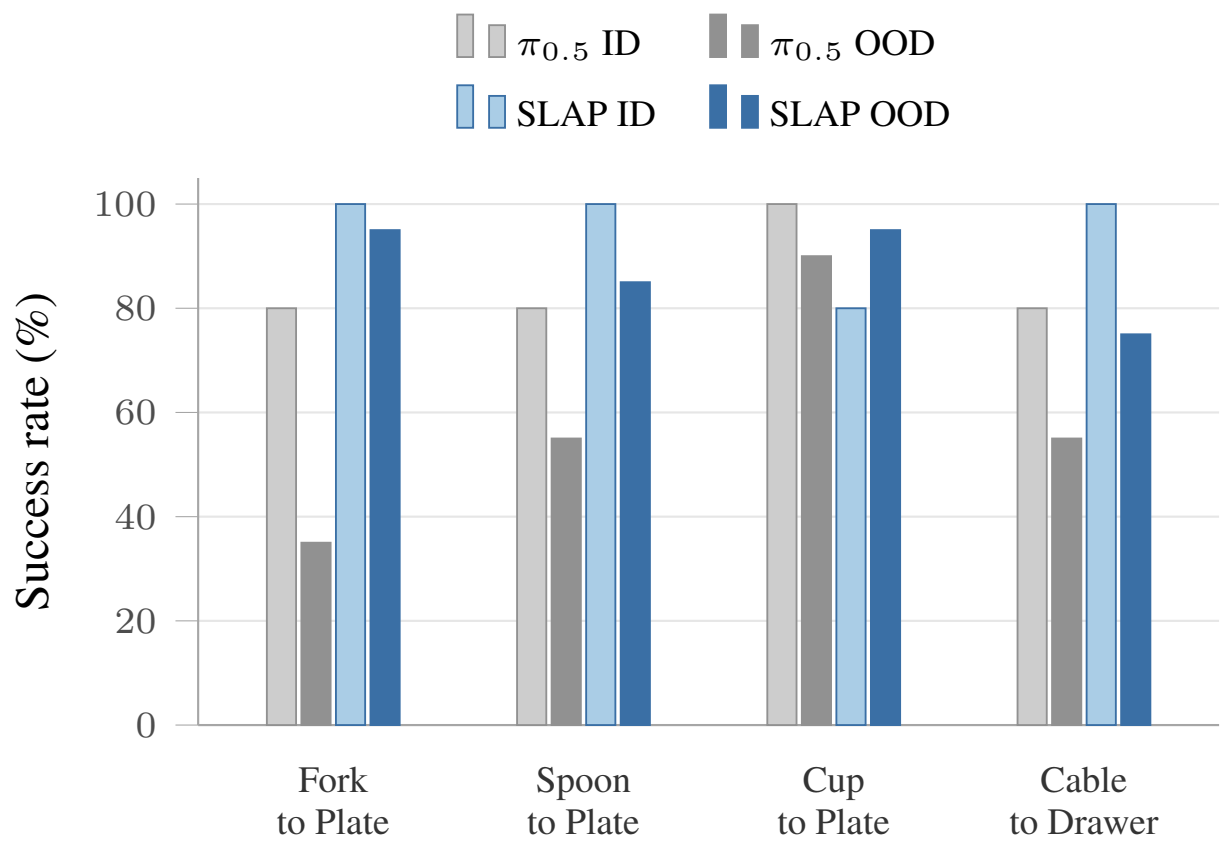
\begin{figure}[t]
\centering
\begin{tikzpicture}
\begin{axis}[
    width=\linewidth,
    height=5.2cm,
    ybar=1pt,
    bar width=5.5pt,
    ymin=0,
    ymax=105,
    ylabel={Success rate (\%)},
    ylabel style={font=\small},
    symbolic x coords={Fork,Spoon,Cup,Cable},
    xtick=data,
    xticklabels={
        {Fork\\to Plate},
        {Spoon\\to Plate},
        {Cup\\to Plate},
        {Cable\\to Drawer}
    },
    xticklabel style={
        font=\scriptsize,
        align=center,
        text=black!80
    },
    ytick={0,20,40,60,80,100},
    yticklabel style={
        font=\scriptsize,
        text=black!70
    },
    enlarge x limits=0.18,
    axis x line*=bottom,
    axis y line*=left,
    axis line style={black!35},
    tick align=outside,
    tick style={black!35},
    x tick style={draw=none},
    ymajorgrids=true,
    grid style={black!10, thin},
    axis background/.style={fill=white},
    legend style={
        at={(0.5,1.04)},
        anchor=south,
        legend columns=2,
        draw=none,
        fill=none,
        font=\scriptsize,
        /tikz/every even column/.append style={
            column sep=0.8em
        },
        row sep=2pt
    },
    legend cell align={left}
]

\addplot[fill=piLight, draw=piDark, line width=0.35pt]
coordinates {
    (Fork,80) (Spoon,80) (Cup,100) (Cable,80)
};
\addlegendentry{$\pi_{0.5}$ ID}

\addplot[fill=piDark, draw=piDark, line width=0.35pt]
coordinates {
    (Fork,35) (Spoon,55) (Cup,90) (Cable,55)
};
\addlegendentry{$\pi_{0.5}$ OOD}

\addplot[fill=hiwamLight, draw=hiwamDark, line width=0.35pt]
coordinates {
    (Fork,100) (Spoon,100) (Cup,80) (Cable,100)
};
\addlegendentry{\ours{} ID}

\addplot[fill=hiwamDark, draw=hiwamDark, line width=0.35pt]
coordinates {
    (Fork,95) (Spoon,85) (Cup,95) (Cable,75)
};
\addlegendentry{\ours{} OOD}

\end{axis}
\end{tikzpicture}
\caption{
    \textbf{Real-robot success rates.}
    ID denotes the original training configuration; OOD averages
    over four perturbation conditions. \ours{} achieves higher
    average success under both settings, with a smaller decline
    under environmental perturbations.
}
\label{fig:real_robot_results}
\end{figure}

\begin{figure}[t]
    \centering
    \includegraphics[width=\linewidth]{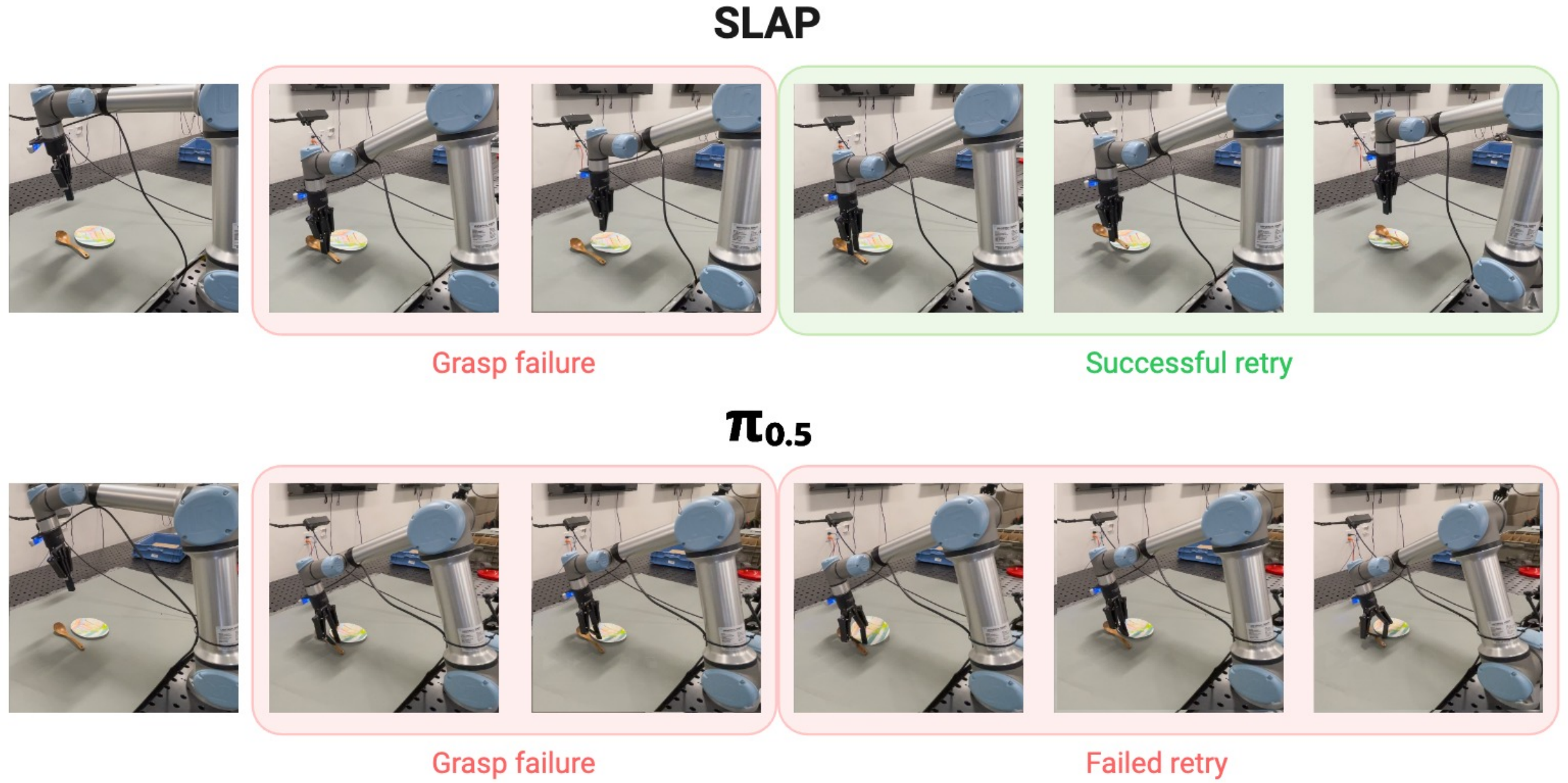}
    \caption{Visual comparison between $\pi{0.5}$ and \ours{} on the task "place the spoon on the plate" with the gripper starting at an unseen position during training. \ours{} quickly recovers after a grasp failure of the spoon, while $\pi_{0.5}$ stuck during the retry.}
    \label{fig:real_robot_compare}
\end{figure}

\noindent\textbf{Real Robot Results.}
We next examine whether the robustness observed in simulation transfers to real-world manipulation. Across four tasks, \ours{} achieves 95.0\% success under in-distribution conditions and 87.5\% under OOD perturbations, compared with 85.0\% and 58.8\% for the robot-pretrained $\pi_{0.5}$ baseline~\cite{pi0.5} (Fig.~\ref{fig:real_robot_results}). This corresponds to a substantially smaller OOD degradation of 7.5 versus 26.2 percentage points. Qualitatively, \ours{} recovers more effectively from execution failures, frequently retrying after dropped objects, whereas $\pi_{0.5}$ often stalls or fails to resume. We show a visual comparison of the retry behavior in Fig. ~\ref{fig:real_robot_compare}. We identify this retry behavior as one of the major reasons causing the difference in real robot experiments, especially when environmental perturbations are introduced. These results demonstrate that high-level future representation prediction enables robust real-world control without large-scale robot-data pretraining.

\subsection{Ablation Study}
\label{sec:ablations}

\begin{table}[t]
\centering
\footnotesize
\renewcommand{\arraystretch}{1.08}
\setlength{\tabcolsep}{8pt}

\textbf{(a) Visual Supervision Space}\par
\vspace{0.2em}

\begin{tabular}{@{}lcc@{}}
\toprule
\textbf{Representation}
& \textbf{LIBERO}
& \textbf{LIBERO-Plus} \\
\midrule
DINO        & 97.3 & 80.8 \\
SigLIP      & 96.7 & 79.9 \\
V-JEPA      & 96.9 & 81.8 \\
\midrule
Video FM    & 97.6 & 74.3 \\
Action Only & 94.1 & 77.2 \\
\bottomrule
\end{tabular}

\vspace{0.4em}
\textbf{(b) Intermediate Read-out Layer}\par
\vspace{0.2em}

\begin{tabular}{@{}lcc@{}}
\toprule
\textbf{Layer}
& \textbf{LIBERO}
& \textbf{LIBERO-Plus} \\
\midrule
30 & 96.1 & 75.8 \\
20 & 96.0 & 78.3 \\
15 & 97.3 & 80.8 \\
8  & 91.4 & 70.7 \\
\bottomrule
\end{tabular}

\caption{
    \textbf{Ablations of visual supervision and read-out depth.}
    \textbf{(a)} Semantic supervision improves LIBERO-Plus robustness.
    \textbf{(b)} Layer 15 outperforms the final layer with
    $2\times$ faster inference.
}
\label{tab:ablation_results}
\end{table}

\noindent\textbf{Visual Supervision Space.}
We first study how the supervision target of the visual branch affects policy
performance. All variants use the same architecture and action supervision,
differing only in the visual training target. We compare high-level
representations from DINOv3, SigLIP, and V-JEPA against conventional
pixel-level video flow matching and an action-only variant with no explicit
visual objective.

The table (a) of  Tab.~\ref{tab:ablation_results} reveals a clear difference
between in-distribution performance and robustness. Pixel supervision achieves
the strongest LIBERO score (97.6), but its performance drops substantially on
LIBERO-Plus to 74.3. In contrast, DINO, SigLIP, and V-JEPA achieve 80.8, 79.9,
and 81.8 on LIBERO-Plus, respectively, while retaining similar performance on
standard LIBERO.

Interestingly, the action-only model reaches 77.2 on LIBERO-Plus,
outperforming the pixel-supervised variant despite having no explicit visual
prediction objective. This suggests that pixel prediction can itself introduce
sensitivity to low-level visual details. At the same time, action-only training
reduces standard LIBERO performance to 94.1, and its LIBERO-Plus performance also lags behind other variants with future semantic latent supervision. This indicates that predicting future visual
latents remains beneficial for downstream action generation when the supervision space is appropriately
chosen.

Most importantly, the robustness improvement is consistent across DINO,
SigLIP, and V-JEPA. Despite their different pretraining objectives, all three
outperform pixel prediction under environmental perturbations, suggesting that
the gain arises from moving future prediction away from pixel-level
reconstruction rather than from a property unique to a particular visual
encoder.

\noindent\textbf{Intermediate Read-out Layer.}
We next study the depth at which the visual and action predictions are read
out from the pretrained video DiT. The table (b) of
Tab.~\ref{tab:ablation_results} shows that using an intermediate layer is
important: $K=15$ achieves the strongest performance on both LIBERO and
LIBERO-Plus, outperforming the final layer ($K=30$) as well as a much earlier
read-out ($K=8$). The trend suggests a trade-off in backbone depth. Very early layers have not
yet performed sufficient visual processing and video--action interaction,
while later layers become increasingly specialized toward the original
video-generation objective. The intermediate layers provide a useful operating point where rich scene
structure has emerged without requiring the full generation-specific
computation of the pretrained backbone. This suggests that the later
generation-specialized layers are not necessary for effective control and can
be removed to improve both performance and inference efficiency.

\begin{figure}[t]
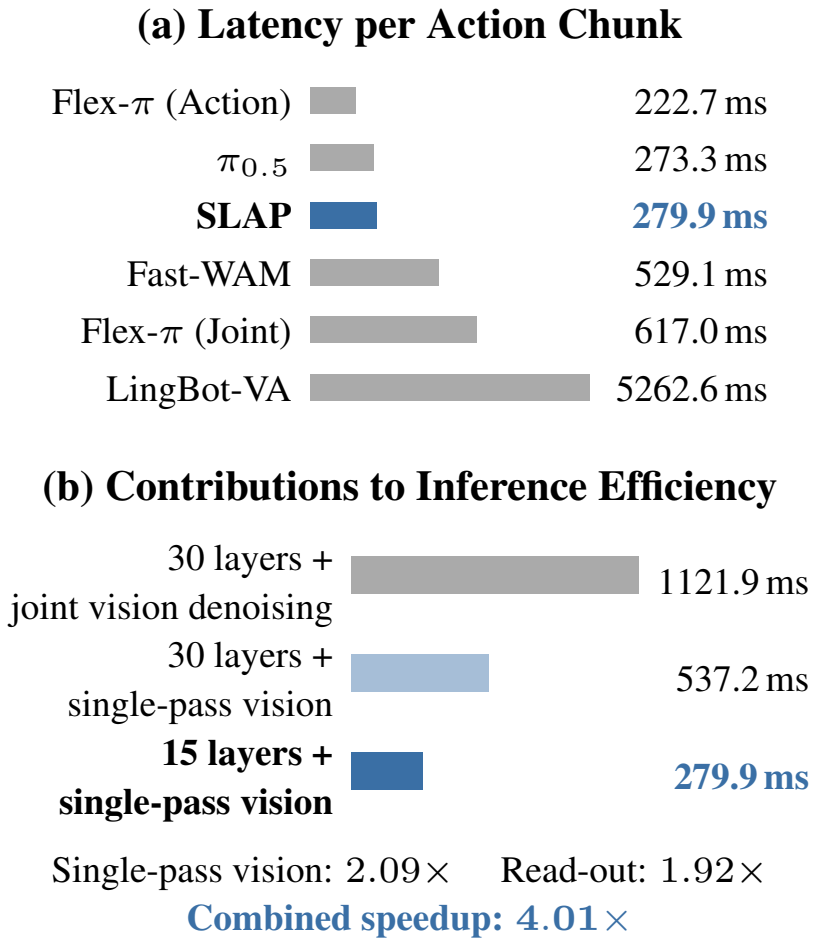

    \centering

    {\footnotesize\bfseries (a) Latency per Action Chunk\par}
    \vspace{0.4em}

    \begingroup
    \scriptsize
    \setlength{\tabcolsep}{2pt}
    \renewcommand{\arraystretch}{1.35}

    \begin{tabular}{r@{\hspace{0.5em}}l@{\hspace{0.5em}}r}
        Flex-$\pi$ (Action) &
        \makebox[1.9cm][l]{%
            \textcolor{baselinegray}{\rule{0.30cm}{5pt}}} &
        222.7\,ms \\

        $\pi_{0.5}$ &
        \makebox[1.9cm][l]{%
            \textcolor{baselinegray}{\rule{0.42cm}{5pt}}} &
        273.3\,ms \\

        \textbf{\ours{}} &
        \makebox[1.9cm][l]{%
            \textcolor{hiwamblue}{\rule{0.44cm}{5pt}}} &
        \textcolor{hiwamblue}{\textbf{279.9\,ms}} \\

        Fast-WAM &
        \makebox[1.9cm][l]{%
            \textcolor{baselinegray}{\rule{0.85cm}{5pt}}} &
        529.1\,ms \\

        Flex-$\pi$ (Joint) &
        \makebox[1.9cm][l]{%
            \textcolor{baselinegray}{\rule{1.10cm}{5pt}}} &
        617.0\,ms \\

        LingBot-VA &
        \makebox[1.9cm][l]{%
            \textcolor{baselinegray}{\rule{1.85cm}{5pt}}} &
        5262.6\,ms \\
    \end{tabular}
    \endgroup

    \par\vspace{0.9em}

    {\footnotesize\bfseries (b) Contributions to Inference Efficiency\par}
    \vspace{0.4em}

    \begingroup
    \scriptsize
    \setlength{\tabcolsep}{2pt}
    \renewcommand{\arraystretch}{1.15}

    \begin{tabular}{r@{\hspace{0.5em}}l@{\hspace{0.5em}}r}
        \begin{tabular}[c]{@{}r@{}}
            30 layers + \\
            joint vision denoising
        \end{tabular}
        &
        \makebox[1.9cm][l]{%
            \textcolor{baselinegray}{\rule{1.900cm}{7pt}}}
        &
        1121.9\,ms \\[0.6em]

        \begin{tabular}[c]{@{}r@{}}
            30 layers + \\
            single-pass vision
        \end{tabular}
        &
        \makebox[1.9cm][l]{%
            \textcolor{hiwamblue!45}{\rule{0.910cm}{7pt}}}
        &
        537.2\,ms \\[0.6em]

        \begin{tabular}[c]{@{}r@{}}
            \textbf{15 layers +}\\
            \textbf{single-pass vision}
        \end{tabular}
        &
        \makebox[1.9cm][l]{%
            \textcolor{hiwamblue}{\rule{0.474cm}{7pt}}}
        &
        \textcolor{hiwamblue}{\textbf{279.9\,ms}} \\
    \end{tabular}

    \par\vspace{0.6em}
    Single-pass vision: $2.09\times$
    \quad Read-out: $1.92\times$\par
    \vspace{0.15em}
    \textcolor{hiwamblue}{%
        \textbf{Combined speedup: $\mathbf{4.01\times}$}}

    \endgroup

    \caption{
        \textbf{Inference efficiency.}
        \textbf{(a)} \ours{} is $2.2\times$ faster than
        Flex-$\pi$ (Joint) at comparable LIBERO-Plus performance. \ours{} reaches the similar inference latency as $\pi_{0.5}$ and Flex-$\pi$ (Action).
        \textbf{(b)} Replacing joint denoising with single-pass
        visual prediction reduces latency from 1121.9 to 537.2\,ms.
        Reading out at layer 15 further reduces latency to
        279.9\,ms, yielding a $4.01\times$ overall speedup.
    }
    \label{fig:inference_latency}
\end{figure}

\noindent\textbf{Inference Speed.}
We quantify the efficiency benefit of \ours{}. We measure the wall-clock latency
of one policy rollout chunk, from receiving an observation to producing the
predicted action chunk. All methods are evaluated under the same input setting
and GPU synchronization protocol, and we report the average latency over
10 runs after warmup.

\ours{} requires 279.9\,ms per action chunk, comparable to $\pi_{0.5}$
at 273.3\,ms and close to the 222.7\,ms action-only Flex-$\pi$ variant.
Importantly, \ours{} achieves 80.8\% on LIBERO-Plus, essentially matching
the 80.9\% performance of  Flex-$\pi$ Joint, while being $2.2 \times$ faster. Compared with other WAMs, \ours{} is approximately $19\times$
faster than LingBot-VA, and $1.9\times$ faster than
Fast-WAM, as shown in Fig.~\ref{fig:inference_latency}(a).

This efficiency comes from two complementary design
choices: the visual branch predicts the future representation in a single
forward pass, while the intermediate read-out avoids executing the full
video DiT. We demonstrate how each design contributes to the final efficiency in Fig.~\ref{fig:inference_latency}(b) Together, these results show that \ours{} retains the robustness
benefit of predictive world modeling while operating at a latency much closer
to action-only and VLA policies.

\section{Discussion}
\paragraph{Is Pretrained WAN Checkpoint Important for Policy Performance?}
We evaluate how the pretrained checkpoint of WAN affects the performance final policy quality. We randomly initialize the WAN model and perform the same training procedure as SLAP on LIBERO. We evaluate the policy success rate on LIBERO and LIBERO-Plus. The results are shown in Table ~\ref{tab:initialization}. There is a huge performance gap between the pretrained checkpoint and random initialization on both benchmarks, especially LIBERO-Plus. We highlight this as the effect of pixel-level video model pretraining, which teaches the general prior of dynamics, object interactions, and other world knowledge. This is the key motivation for us to use a pretrained video model as the backbone for SLAP.

\begin{center}
\begin{minipage}{\linewidth}
\centering
\small
\resizebox{0.98\linewidth}{!}{%
\begin{tabular}{l||cc}
\toprule
\textbf{Initialization} & \textbf{LIBERO} & \textbf{LIBERO-Plus}\\
\midrule
Pretrained checkpoint (SLAP) & 97.3 & 80.8 \\
Random initialization & 80.4 & 59.8 \\
\bottomrule
\end{tabular}%
}
\captionof{table}{LIBERO and LIBERO-Plus results for two types of
video backbone initialization. 1) The top initializes from the
pretrained WAN checkpoint. 2) The bottom is random initialization.}
\label{tab:initialization}
\end{minipage}
\end{center}

\paragraph{Does \ours{} Scale with More Training Data and How Data Efficient?}

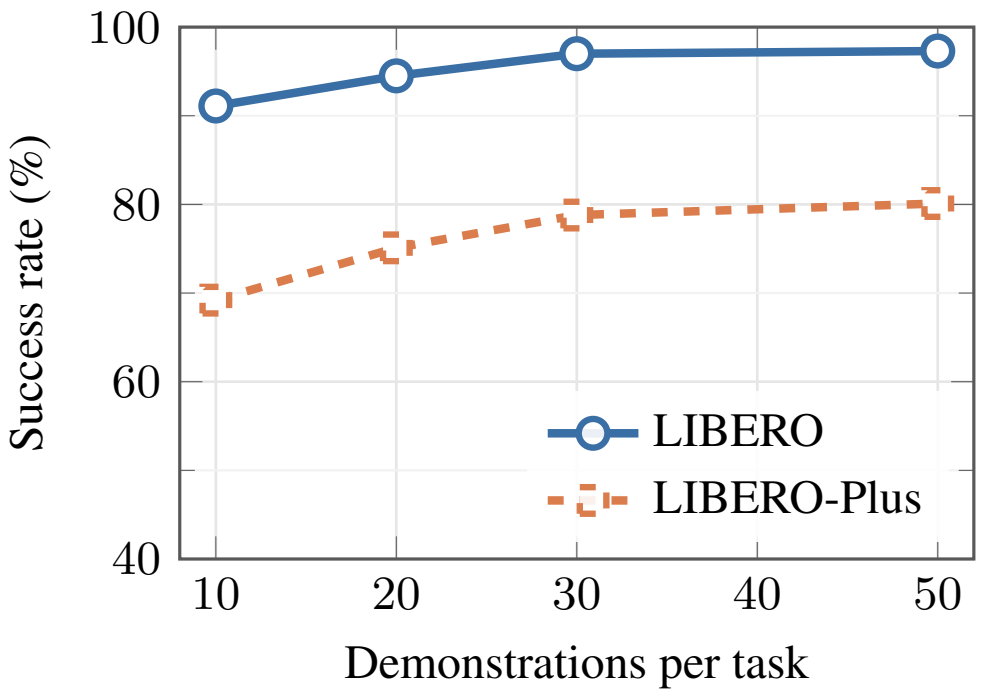
\begin{figure}[t]
    \centering
    \begin{tikzpicture}
        \begin{axis}[
            width=0.82\linewidth,
            height=5.1cm,
            xmin=8,
            xmax=52,
            ymin=40,
            ymax=100,
            ytick={60,65,70,75,80,85},
            ytick={0,20,40,60,80,100},
            xlabel={Demonstrations per task},
            ylabel={Success rate (\%)},
            axis line style={black!65, line width=0.6pt},
            tick style={black!65},
            tick label style={font=\small},
            label style={font=\small},
            grid=both,
            major grid style={black!10, line width=0.5pt},
            minor grid style={black!5},
            minor y tick num=1,
            legend style={
                at={(0.97,0.03)},
                anchor=south east,
                draw=none,
                fill=white,
                fill opacity=0.90,
                text opacity=1,
                font=\small,
                row sep=1pt,
            },
            legend cell align={left},
            clip=false,
            unbounded coords=jump,
        ]

        \addplot[
            color={rgb,255:red,58;green,111;blue,165},
            line width=1.6pt,
            mark=*,
            mark size=2.7pt,
            mark options={
                fill=white,
                draw={rgb,255:red,58;green,111;blue,165},
                line width=1.2pt
            },
        ] coordinates {
            (10,91.1)
            (20,94.5)
            (30,97.0)
            (50,97.3)
        };
        \addlegendentry{LIBERO}

        \addplot[
            color={rgb,255:red,218;green,124;blue,76},
            line width=1.6pt,
            dashed,
            mark=square*,
            mark size=2.5pt,
            mark options={
                fill=white,
                draw={rgb,255:red,218;green,124;blue,76},
                line width=1.2pt
            },
        ] coordinates {
            (10,69.2)
            (20,75.1)
            (30,78.8)
            (50,80.1)
        };
        \addlegendentry{LIBERO-Plus}

        \end{axis}
    \end{tikzpicture}
    \caption{
        Scaling behavior of \ours{} as the number of training demonstrations
        per task increases. We report the average success rate on LIBERO and
        LIBERO-Plus.
    }
    \label{fig:scaling_test}
\end{figure}

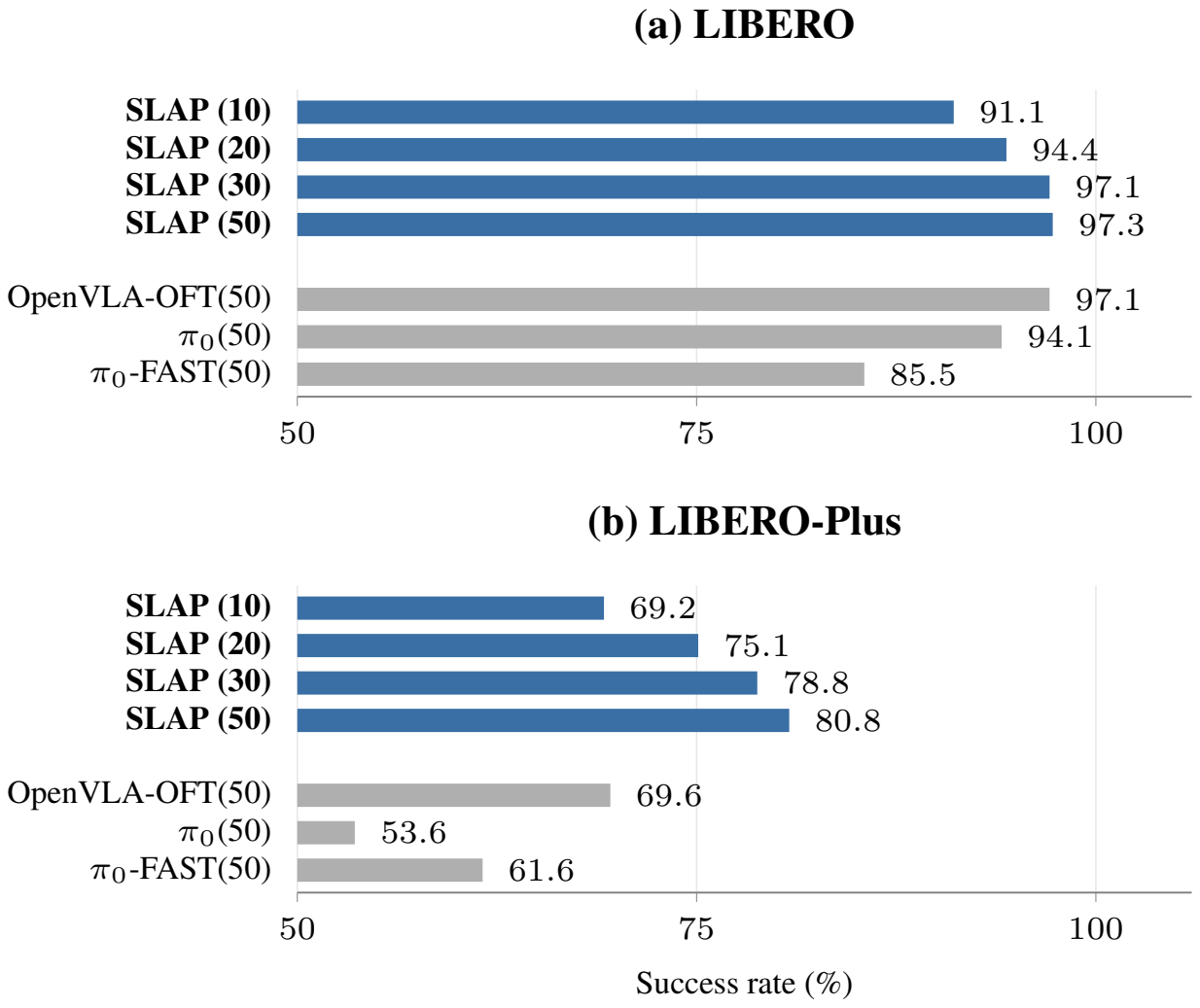
\begin{figure}[t]
    \centering

    \definecolor{scalingblue}{RGB}{58,111,165}
    \definecolor{scalinggray}{RGB}{175,175,175}

    \pgfplotsset{
        paperscaling/.style={
            width=\linewidth,
            height=3.9cm,
            xbar,
            bar width=5pt,
            bar shift=0pt,
            xmin=50,
            xmax=106,
            ymin=0.4,
            ymax=8.6,
            y dir=reverse,
            xtick={50,75,100},
            ytick={1,2,3,4,6,7,8},
            yticklabels={
                \textbf{SLAP (10)},
                \textbf{SLAP (20)},
                \textbf{SLAP (30)},
                \textbf{SLAP (50)},
                OpenVLA-OFT(50),
                $\pi_0$(50),
                $\pi_0$-FAST(50)
            },
            axis x line*=bottom,
            axis y line*=left,
            axis line style={black!50, line width=0.4pt},
            y axis line style={draw=none},
            tick align=outside,
            major tick length=2pt,
            ytick style={draw=none},
            tick label style={font=\scriptsize},
            label style={font=\scriptsize},
            title style={font=\small\bfseries},
            xmajorgrids=true,
            ymajorgrids=false,
            grid style={black!10, line width=0.3pt},
            point meta=x,
            nodes near coords={
                \pgfmathprintnumber[
                    fixed,
                    precision=1,
                    fixed zerofill
                ]{\pgfplotspointmeta}
            },
            every node near coord/.append style={
                anchor=west,
                xshift=2pt,
                font=\scriptsize,
                text=black
            },
            clip=true,
        }
    }

    \newcommand{\paperscalingpanel}[4]{%
        \resizebox{0.98\linewidth}{!}{%
            \begin{tikzpicture}
                \begin{axis}[
                    paperscaling,
                    title={#1},
                    #4
                ]
                    \addplot[
                        fill=scalingblue,
                        draw=none,
                        every node near coord/.append style={
                            font=\scriptsize\bfseries
                        }
                    ] coordinates {#2};

                    \addplot[
                        fill=scalinggray,
                        draw=none
                    ] coordinates {#3};
                \end{axis}
            \end{tikzpicture}%
        }%
    }

    \paperscalingpanel
        {(a) LIBERO}
        {
            (91.1,1)
            (94.4,2)
            (97.1,3)
            (97.3,4)
        }
        {
            (97.1,6)
            (94.1,7)
            (85.5,8)
        }
        {}

    \par\vspace{0.5em}

    \paperscalingpanel
        {(b) LIBERO-Plus}
        {
            (69.2,1)
            (75.1,2)
            (78.8,3)
            (80.8,4)
        }
        {
            (69.6,6)
            (53.6,7)
            (61.6,8)
        }
        {xlabel={Success rate (\%)}}

    \caption{
        \ours{} is more data efficient comparing to many VLA models. We compare \ours{} performance on LIBERO and LIBERO-Plus with 10/20/30/50 training demos each task in LIBERO and compare with VLA models trained on 50 demos each task. Numbers in brackets represent the number of demos each task used for training.
    }
    \label{fig:data_efficiency_test}
\end{figure}

We evaluate how \ours{} scales with the amount of task-specific training data.
Specifically, we train separate models using 10, 20, 30, and 50 demonstrations
per task from LIBERO and evaluate each model on both LIBERO and LIBERO-Plus.
As shown in Fig.~\ref{fig:scaling_test}, performance improves consistently as
the number of demonstrations increases. Notably, with only 10 demonstrations
per task, \ours{} already achieves a success rate of 69.2\% on LIBERO-Plus, performance comparable to strong VLA
baselines, including OpenVLA-OFT and $\pi_0$-FAST, highlighting its data
efficiency and robustness. We show detailed comparisons in Fig.~\ref{fig:data_efficiency_test}. Due to computational constraints, we restrict this
analysis to LIBERO rather than conducting a comprehensive scaling study on
larger robotic datasets. Nevertheless, these results provide preliminary
evidence that \ours{} is data efficient and  continues to benefit from additional training data.

\paragraph{Is Future Semantic Latent Prediction Important for Policy Performance?}
In this section, we explore whether SLAP's performance comes from learning predictive information about future scene dynamics or simply from the auxiliary semantic supervision. We conducted the ablation experiment so that the visual branch now only produces the semantic latents of the current observation frame without predicting any future semantic latents. We follow the standard training procedure from SLAP on LIBERO, and we evaluate both LIBERO and LIBERO-Plus. The results are shown in Tab.~\ref{tab:future_vs_current}. The future latent prediction method, which SLAP uses, has clear performance gap on both LIBERO (2.9) and LIBERO-Plus (8.0). We believe that this demonstrates the positive effect of predicting future semantic latents during model training, which benefits policy performance.

\begin{center}
\small
\resizebox{0.98\linewidth}{!}{%
\begin{tabular}{l||cc}
\toprule
\textbf{Method} & \textbf{LIBERO} & \textbf{LIBERO-Plus}\\
\midrule
Future Latent Prediction (SLAP) & 97.3 & 80.8  \\
Current Latent Reconstruction & 94.4 & 72.8 \\
\bottomrule
\end{tabular}%
}
\captionof{table}{LIBERO and LIBERO-Plus results for two types of visual branch supervision method: 1) The top is to predict future semantic latents which SLAP uses. 2) The bottom only reconstructs the current observation frame without any future latent prediction.}
\label{tab:future_vs_current}
\end{center}

\section{Conclusion}

We present SLAP, a World-Action Model that replaces pixel-level future prediction with direct regression of semantic visual representations. This objective improves robustness to environmental perturbations and efficiency of policy inference through single-pass visual prediction. Reading out from an intermediate video-transformer layer further improves control performance and reduces computation. Across LIBERO, LIBERO-Plus, and real-robot tasks, SLAP achieves strong performance without large-scale robot-data pretraining while operating at inference speeds close to standard VLA policies. Our results suggest that semantic predictive representations provide a more suitable post-training target than pixel reconstruction for robust and efficient robot control. Although \ours{} achieves promising results in both simulation benchmarks and real experiments, its effectiveness is still unverified on a much larger training scale. This is currently beyond our research scope and compute resources, and we would like to mark this as a future direction. However, we still want to highlight \ours{} as a design to effectively and efficiently post-train a video model backbone for robust downstream action generation without large scale robotic pretraining. We believe that this is still valuable in robotics when pretraining data and compute resources are constrained.

{
    \small
    \balance
    \bibliographystyle{ieeenat_fullname}
    \bibliography{main}
}

\clearpage

\section*{Appendix}
\appendix
\section{LIBERO-Plus Per-Perturbation Breakdown for Ablations}
\label{sec:appendix_pertubation_breakdown}
In Tab.~\ref{tab:appendix_representation_libero_plus_break_down}, we provide the detailed success rate breakdown of perturbations for models trained with different supervision signals. The clearest trend is that standard video flow matching degrades robustness under visually disruptive perturbations, especially camera viewpoint and sensor noise. This is consistent with our hypothesis that pixel-oriented supervision encourages the backbone to model low-level appearance details that are brittle under visual shift. At the same time, video flow matching performs better on robot and language perturbations than DINO supervision. We do not have strong evidence for the exact cause of this effect, so we avoid over-interpreting it, but it suggests that different perturbation types stress different aspects of the learned representation. The action-only variant further supports this interpretation: it remains relatively robust on camera and noise perturbations, yet underperforms more clearly on language. Taken together, these results suggest that semantic latents supervision provides the best overall balance, improving robustness to nuisance visual changes while preserving strong task performance.

In Tab.~\ref{tab:appendix_readout_layer_libero_plus_break_down}, we show success rate breakdown for models trained with different read-out layers. The per-perturbation breakdown shows that the advantage of intermediate read-out is consistent across multiple perturbation types. The middle layer ($K=15$) gives the best overall result and is particularly strong under camera, light, and noise perturbations. In contrast, final-layer read-out ($K=30$) degrades robustness substantially under camera perturbation, while very early read-out ($K=8$) performs worse across most categories. This is broadly consistent with our hypothesis that late layers are increasingly specialized to pixel-level generation, whereas early layers are not yet sufficiently informative for control. We note, however, that some categories such as robot and background do not follow this trend perfectly, so we interpret the intermediate-layer advantage as an overall empirical pattern rather than a universal rule.
\begin{center}
\small
\resizebox{0.98\linewidth}{!}{%
\begin{tabular}{l||cccccccc}
\toprule
\textbf{Representation} & \textbf{Camera} & \textbf{Robot} & \textbf{Language} & \textbf{Light} & \textbf{Background} & \textbf{Noise} & \textbf{Layout} & \textbf{Total} \\
\midrule
DINOv3 & 90.2 & 55.5 & 81.2 & 97.1 & 65.4 & 95.3 & 78.4 & 80.8 \\
SigLIP & 87.3 & 57.0 & 81.5 & 97.2 & 66.3 & 90.5 & 79.5 & 79.9\\
V-JEPA & 89.7 & 60.8 & 77.8 & 93.4 & 79.5 & 92.8 & 80.1 & 81.8\\
\midrule
Video FM & 50.9 & 74.5 & 90.6 & 95.9 & 58.9 & 72.0 & 79.0 & 74.3 \\
action-only & 85.7 & 58.0 & 64.0 & 91.5 & 71.4 & 92.6 & 78.5 & 77.2 \\
\bottomrule
\end{tabular}%
}
\captionof{table}{Per-perturbation LIBERO-Plus breakdown for different supervision representations.}
\label{tab:appendix_representation_libero_plus_break_down}
\end{center}

\begin{center}
\small
\resizebox{0.98\linewidth}{!}{%
\begin{tabular}{l||cccccccc}
\toprule
\textbf{Layer} & \textbf{Camera} & \textbf{Robot} & \textbf{Language} & \textbf{Light} & \textbf{Background} & \textbf{Noise} & \textbf{Layout} & \textbf{Total} \\
\midrule
30 & 59.3 & 66.6 & 79.8 & 93.3 & 79.8 & 80.5 & 77.0 & 75.8 \\
20 & 83.1 & 56.3 & 76.3 & 94.5 & 66.7 & 91.0 & 80.4 & 78.3 \\
15 & 90.2 & 55.5 & 81.2 & 97.1 & 65.4 & 95.3 & 78.4 & 80.8 \\
8  & 82.4 & 52.3 & 68.2 & 90.6 & 40.7 & 82.2 & 73.4 & 70.7 \\
\bottomrule
\end{tabular}%
}
\captionof{table}{Per-perturbation LIBERO-Plus breakdown for the read-out layer ablation.}
\label{tab:appendix_readout_layer_libero_plus_break_down}
\end{center}

\section{RoboTwin Results}
\label{sec:robotwin_results}

Tab.~\ref{tab:robotwin_results} reports results on RoboTwin under both clean
and perturbed evaluation settings. \ours{} achieves 90.01\% success in the
clean setting and 90.04\% under perturbations, resulting in an overall success
rate of 90.0\%. Notably, its performance remains essentially unchanged under
environmental perturbations, indicating that the learned policy retains strong
robustness across different perturbations.

\ours{} substantially outperforms $\pi_0$ and $\pi_{0.5}$ while remaining
competitive with recent WAMs such as Fast-WAM and LingBot-VA. We emphasize
that these results are obtained under a more constrained training budget.
Our RoboTwin experiments use only 8 A6000 GPUs, limiting the available batch
size relative to larger-scale training setups such as Fast-WAM. Despite this
reduced training throughput, \ours{} reaches within 1.8 points of Fast-WAM in
overall success rate while requiring no large-scale robot data pretraining.

\begin{table}[H]
    \centering
    \footnotesize
    \setlength{\tabcolsep}{4pt}
    \renewcommand{\arraystretch}{1.05}
    \begin{tabular}{l c|ccc}
        \toprule
        \textbf{Model}
        & \textbf{Robot PT}
        & \textbf{Clean}
        & \textbf{Pert.}
        & \textbf{Overall} \\
        \midrule
        $\pi_0$~\cite{pi0}
        & Yes & 65.92 & 58.40 & 62.2 \\
        $\pi_{0.5}$~\cite{pi0.5}
        & Yes & 82.74 & 76.76 & 79.8 \\
        LingBot-VA~\cite{lingbot-va}
        & Yes & 92.90 & 91.50 & 92.2 \\
        Fast-WAM~\cite{fastwam}
        & No & 91.88 & 91.78 & 91.8 \\
        \midrule
        \textbf{\ours{} (WAN2.2)}
        & No & 90.01 & 90.04 & 90.0 \\
        \bottomrule
    \end{tabular}
    \caption{
        Comparison on RoboTwin.
        \textbf{Robot PT} indicates whether the model uses large-scale
        robot-data pretraining prior to RoboTwin fine-tuning.
    }
    \label{tab:robotwin_results}
\end{table}

\section{How is \ours{} Inference Design Different from Other Concurrent Work?}
\label{sec:supp_model_arch_design}

\begin{figure*}[h]
    \centering
    \includegraphics[width=\textwidth]{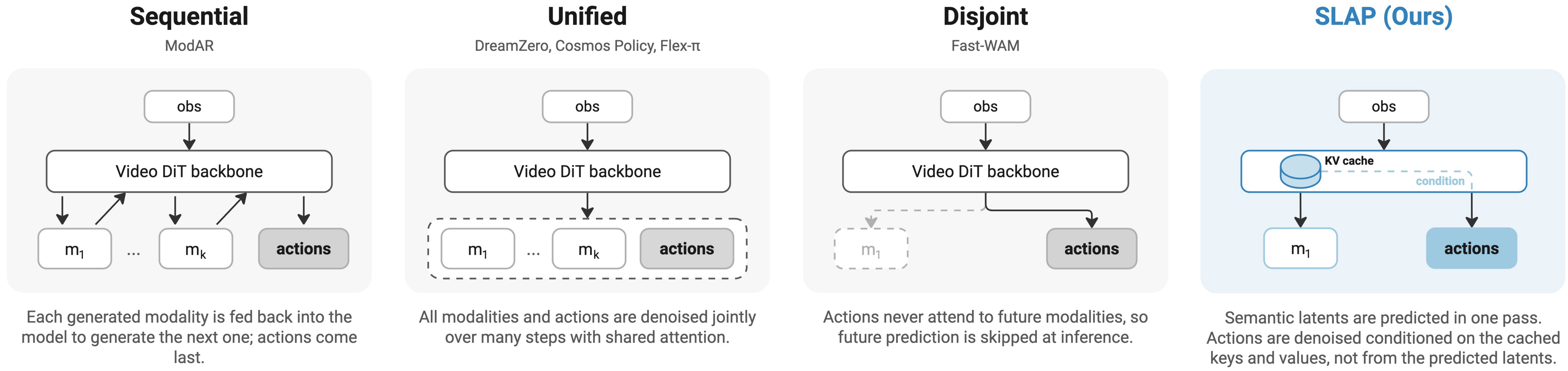}
    \caption{We compare the inference design of SLAP with some other classic design choices. We adopted and modified this illustration from ModAR. $m_1$ through $m_k$ represents the different modalities the model can generate. \textbf{Sequential:} This is the IDM design which sequentially generates modalities. Each modality output gets fed back into the model for the generation of the next modality. \textbf{Unified:} This is what most WAM follows, where all the modalities jointly denoise over the steps. \textbf{Disjoint:} This is what Fast-WAM follows. During training Fast-WAM's action tokens do not attend to visual tokens, so during inference, Fast-WAM drops video denoising and only generates actions. \textbf{SLAP:} Lastly, we show SLAP's inference design. SLAP performs visual generation with a single forward pass and caches all the keys and values. Then action starts to denoise with the cached tokens as conditions.}
    \label{fig:model_arch_compare}
\end{figure*}

\ours{} does not need to iteratively denoise heavy visual features along with actions like many other WAM do \cite{flexpi, cosmos_policy, dreamzero}, which we show as the \textbf{Unified} design in Fig.~\ref{fig:model_arch_compare}. Unified design creates large overhead during policy inference. \ours{} maintains the IDM-style policy generation, so the action denoising can still benefit from the pre-generated visual anchors. We show that \ours{} obtains better performance comparing to Fast-WAM \cite{fastwam}, which drops the visual branch completely during inference, shown as the \textbf{Disjoint} design in the figure. \ours{} is also different from other IDMs like ModAR \cite{modar}, shown as \textbf{Sequential} in the figure, which sequentially generates different modalities and feeds in previously generated output as conditions for the next modality. We find that the cached keys and values during visual generation can serve as good conditioning signal for action denoising. Therefore, we do not need to feed the generated visual outputs back into model.

\section{How Does REPA-style Training Work?}
There is a line of work in image and video  generation termed representation alignment (REPA) which also leverages semantic latent as an auxiliary supervision signal during model training \cite{repa,repa-e,videorepa}. REPA aligns the intermediate feature of the model backbone directly with semantic latent, which forms the representation alignment loss. This loss trains only part of the model, usually the first half of the layers. REAP also maintains a regular diffusion/flow matching loss that trains the whole model. During inference, the model performs the standard sampling procedure as a diffusion model without any representation alignment. We adapted this way of training for robot control. We started from the same model architecture as \ours{} and the same parameter initialization. We extracted the intermediate visual features of the $15_{th}$ layer and aligned them with the DINOv3 representation per-frame. We kept the flow matching loss of both the video branch and action branch which trained all layers. We used the same training configurations as SLAP on LIBERO and evaluated on LIBERO and LIBERO-Plus. We show the results in Tab.~\ref{tab:repa_style_compare}. REPA-style training achieves slightly better performance on LIBERO which is the in-distribution training data, but much lower success rate on LIBERO-Plus.

\begin{center}
\small
\resizebox{0.98\linewidth}{!}{%
\begin{tabular}{l||cc}
\toprule
\textbf{Method} & \textbf{LIBERO} & \textbf{LIBERO-Plus}\\
\midrule
SLAP & 97.3 & 80.8  \\
REPA-style training & 98.0 & 72.1 \\
\bottomrule
\end{tabular}%
}
\captionof{table}{LIBERO and LIBERO-Plus results for 1) SLAP on the top row. 2) The REPA-style training on the bottom row.}
\label{tab:repa_style_compare}
\end{center}

\section{How Does SLAP Compare to Flex-$\pi$ without Robot Pretraining?}
We fine-tuned Flex-$\pi$ using their released code base. We initialized the model from the original WAN checkpoint without any AgiBot data pretraining. We directly trained Flex-$\pi$ on LIBERO just like \ours{}, and evaluated on LIBERO and LIBERO-Plus using the joint setup, which jointly denoises all the modalities. We report the results in Tab.~\ref{tab:flex-pi_no_pretrain_compare}. We show that Flex-$\pi$ has comparable performance to \ours{} on LIBERO, but slightly worse on LIBERO-Plus. Without robot pretraining, \ours{} closes the gap with Flex-$\pi$. However, \ours{} has much faster inference speed compared to Flex-$\pi$ joint (2.2x faster). In particular, \ours{} also consumes less GPU memory, since it takes fewer modalities during training and uses the intermediate read-out design. Thus, given constrained compute resources, \ours{} can be trained more efficiently.

\begin{center}
\small
\resizebox{0.98\linewidth}{!}{%
\begin{tabular}{l||cc}
\toprule
\textbf{Method} & \textbf{LIBERO} & \textbf{LIBERO-Plus}\\
\midrule
SLAP & 97.3 & 80.8  \\
Flex-$\pi$ (no robot pretrain) & 97.8 & 78.9 \\
Flex-$\pi$ (with robot pretrain) & 98.5 & 80.9 \\
\bottomrule
\end{tabular}%
}
\captionof{table}{LIBERO and LIBERO-Plus results for 1) SLAP on the top row. 2) Flex-$\pi$ without robot pretraining on the middle row. 3) Flex-$\pi$ with robot pretraining on the bottom row.}
\label{tab:flex-pi_no_pretrain_compare}
\end{center}

\section{Why not follow the design of Fast-WAM?}
\begin{figure}[H]
    \centering
    \includegraphics[width=\linewidth]{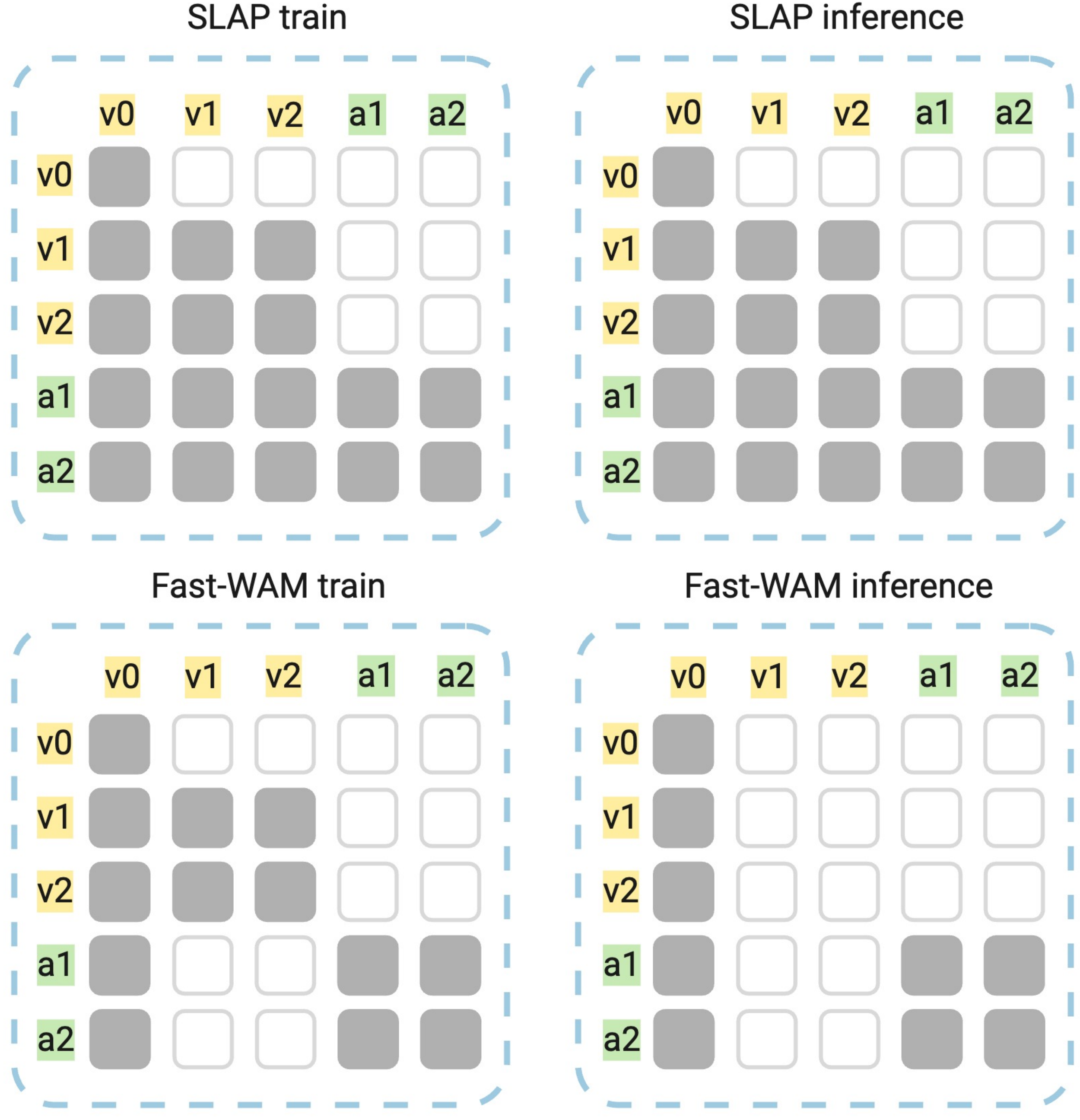}
    \caption{We compare the attention mask design between \ours{} and FastWAM. \ours{} has the same attention mask in training and inference. The action tokens will always attend to the video tokens. FastWAM prevents action tokens attending video tokens during training, and drops future video tokens completely in inference.}
    \label{fig:arch_compare}
\end{figure}

Fast-WAM \cite{fastwam} is a closely related work that also makes special design to improve policy inference speed. During training, Fast-WAM prevents video tokens and action tokens attend to each other. Thus, in policy inference, Fast-WAM can drop future video tokens prediction completely and only denoise action tokens. On the other hand, \ours{} allows action tokens to attend video tokens during training. However, since the video branch is trained with a regression target, it only needs a single forward pass during inference, which adds minimal time overhead. We compare the attention maps from \ours{} and Fast-WAM in Fig.~\ref{fig:arch_compare}. To understand how this design difference can affect the policy performance, we implemented a verison of \ours{} using the same training and inference strategy of FastWAM, which we named SLAP-FastWAM. We trained SLAP-FastWAM on LIBERO with the same setting as SLAP, and evaluated on LIBERO and LIBERO-Plus. We show that SLAP-FastWAM achieves the same performance as SLAP on LIBERO, but is obviously worse on LIBERO-Plus. The results are in
Tab.~\ref{tab:fastwam_compare}.

\begin{center}
\small
\resizebox{0.98\linewidth}{!}{%
\begin{tabular}{l||cc}
\toprule
\textbf{Method} & \textbf{LIBERO} & \textbf{LIBERO-Plus}\\
\midrule
SLAP & 97.3 & 80.8  \\
SLAP-FastWAM & 97.5 & 75.2 \\
\bottomrule
\end{tabular}%
}
\captionof{table}{LIBERO and LIBERO-Plus results for SLAP and SLAP-FastWAM. SLAP-FastWAM achieves almost the same performance on LIBERO but is obviously worse on LIBERO-Plus.}
\label{tab:fastwam_compare}
\end{center}

\end{document}